\documentclass[acmsmall]{acmart}
\usepackage{multirow}
\usepackage{graphicx}
\usepackage{subfig}
\usepackage{array}      
\usepackage{booktabs}   

\usepackage{xcolor}
\AtBeginDocument{%
  }

\setcopyright{acmlicensed}
\copyrightyear{2018}
\acmYear{2018}
\acmDOI{XXXXXXX.XXXXXXX}

\acmJournal{JACM}
\acmVolume{37}
\acmNumber{4}
\acmArticle{111}
\acmMonth{8}

\begin{document}

\title{WSDD11: A Comprehensive Benchmark Dataset and Baseline for Wheat Disease Recognition}





\author{Yuli Zhang}
\affiliation{
  \institution{College of Computer Science and Engineering, Shandong University of Science and Technology}
  \city{Qingdao}
  \country{China}}
\email{yulizhang@sdust.edu.cn}

\author{Shijie Wang}
\affiliation{
  \institution{School of Electrical Engineering and Computer Science, The University of Queensland}
  \city{Brisbane}
  \country{Australia}}
\email{shijie.wang@uq.edu.au}

\author{Haojie Li}
\authornote{Corresponding authors.}
\affiliation{
  \institution{College of Computer Science and Engineering, Shandong University of Science and Technology}
  \city{Qingdao}
  \country{China}}
\email{hjli@sdust.edu.cn}

\author{Hong Zhang}
\affiliation{
  \institution{College of Computer Science and Engineering, Shandong University of Science and Technology}
  \city{Qingdao}
  \country{China}}
\email{skd950087@sdust.edu.cn}

\author{Dong Zhang}
\affiliation{
  \institution{Aerospace Information Technology University}
  \city{Jinan}
  \country{China}}
\email{zhangdong@aitech.edu.cn}

\author{Kamel A. Abd-Elsalam}
\affiliation{
  \institution{Plant Pathology Research Institute, Agricultural Research Center}
  \city{Giza}
  \country{Egypt}
}
\email{kamelabdelsalam@gmail.com}

\renewcommand{\shortauthors}{Zhang et al.}

\begin{abstract}

Wheat disease recognition is critical for crop yield improvement and global food security. However, existing wheat disease datasets often suffer from limited category coverage, sample redundancy, or annotation errors, limiting their representation of the visual diversity of wheat diseases. To address these limitations, we introduce Wheat Surface Disease Dataset 11 (WSDD11), a comprehensive benchmark comprising 6,575 images across 11 categories of common wheat diseases, providing diverse and reliably annotated samples. Wheat disease images exhibit substantial variation across temporal stages and lesion appearance scales, while showing high visual similarity across different disease categories. These challenges make it difficult for uni-modal visual representations to simultaneously maintain intra-disease semantic consistency and capture subtle inter-disease distinctions. To this end, we propose Text-guided Disease Adaptation of CLIP (TGDA-CLIP), utilizing CLIP’s cross-modal alignment capability to enhance disease-specific visual representation learning under the guidance of textual semantics. Technically, TGDA-CLIP leverages Residual Stage Adapter to make CLIP image encoder sensitive to wheat diseases. To obtain refined disease-specific features, we employ position-aware learnable text prompts to interact with visual representations. The prompts can extract shared lesion patterns from visual evidence, while leveraging position encodings to dynamically recalibrate their lesion-specific vectors. Furthermore, to mitigate the training-inference discrepancy introduced by text prompts, we design Global Dual Distillation to transfer refined disease-specific knowledge back to the original CLIP visual branch, acquiring an implicit text-descriptive capacity. Extensive experiments verify that TGDA-CLIP outperforms state-of-the-art methods on WSDD11 and three public plant disease benchmarks. Our dataset and code are available at \url{https://github.com/zhangyuli-li/TGDA-CLIP}.
\end{abstract}

\ccsdesc[500]{Computing methodologies~Computer vision}

\keywords{Dataset, Wheat disease recognition, Text-guided Disease Adaptation, CLIP}


\maketitle

\section{Introduction}
As one of the most essential staple crops worldwide, wheat contributes nearly 20\% of global caloric and protein intake\cite{chai2022multi}. However, recurrent disease outbreaks result in 24–62 million tons of yield loss annually\cite{shiferaw2013crops}, underscoring the necessity of accurate and timely disease identification for sustainable production.

\begin{figure}[t]          
  \centering
  \includegraphics[width=0.7\linewidth]{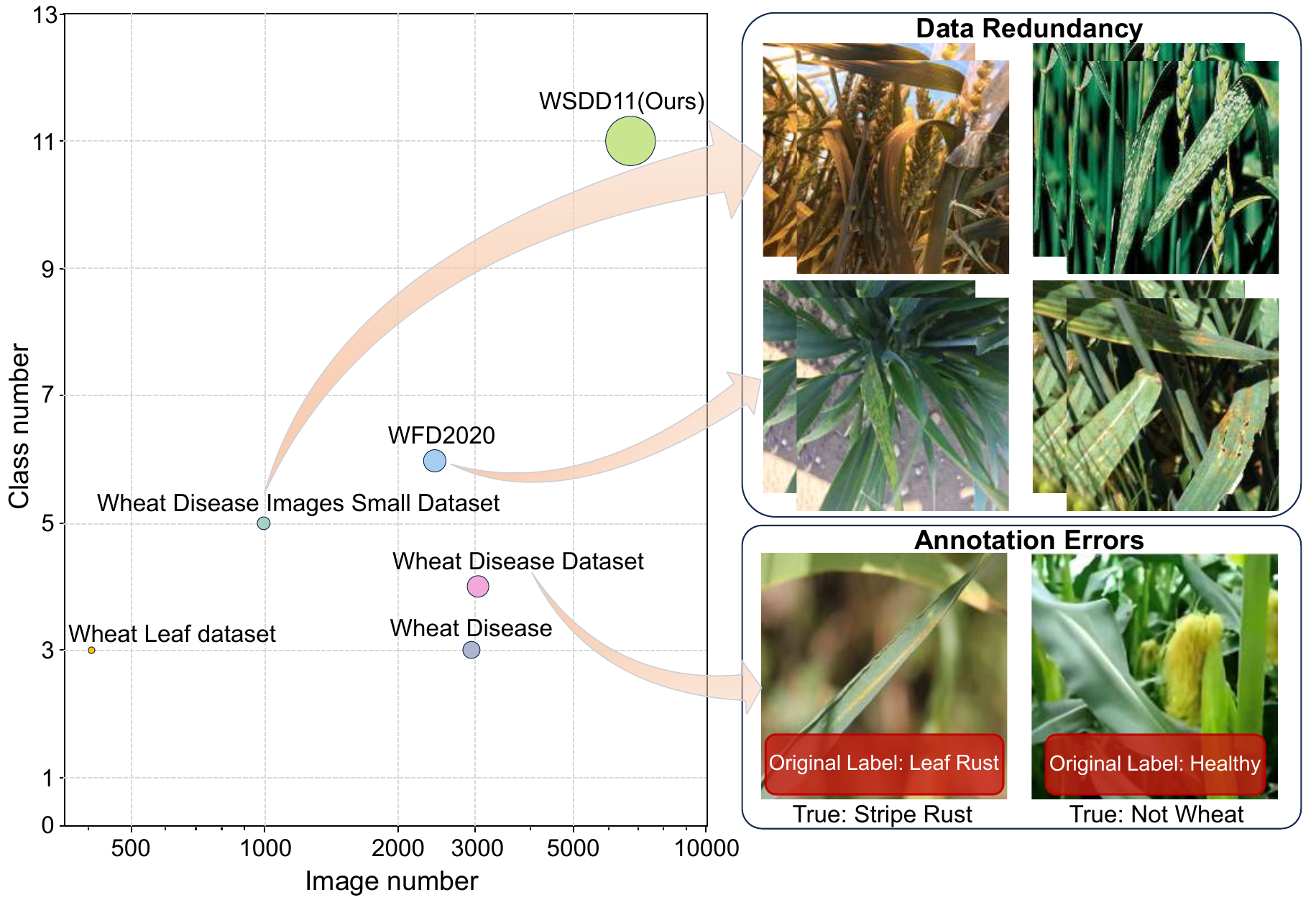}
  \caption{Left: Comparison with other public wheat disease dataset across image number and class. Right: Some datasets suffer from data redundancy or annotation errors.}
  \label{moti}
\end{figure}

With the growing emphasis on plant disease monitoring, numerous datasets have been established to facilitate automated diagnosis across both multi-species and single-crop settings. Representative multi-species disease benchmarks include PlantVillage\cite{hughes2015open}, PlantDoc \cite{singh2020plantdoc}, and PlantWild \cite{wei2024benchmarking}. While these datasets have made substantial contributions to the agricultural field, they lack coverage of wheat-related diseases. Moreover, existing wheat disease datasets, such as Wheat Disease Images Small Dataset \cite{long2023classification}, WFD2020\cite{genaev2021image}, Wheat Leaf Dataset\footnote{https://www.kaggle.com/datasets/olyadgetch/wheat-leaf-dataset/data}, Wheat Disease\footnote{https://www.kaggle.com/datasets/buffyhridoy/wheat-disease} and Wheat Disease Dataset\footnote{https://drive.google.com/drive/folders/1XlwoD8xes1punAzlGSz8mluQXm-CXcOJ}, exhibit several critical limitations. As illustrated in Figure~\ref{moti}, some public datasets encompass a narrow range of disease categories, failing to reflect the diversity of diseases encountered in real-world agricultural scenarios. Furthermore, several datasets also suffer from data redundancy or annotation errors, introducing additional noise into the learning process. These limitations collectively motivate the construction of a dedicated, diverse, and carefully annotated benchmark tailored for wheat disease recognition. 

\begin{table*}
\centering
\caption{Comparison of disease categories between WSDD11 and existing datasets. WSDD11 covers all disease categories present in existing datasets, while excluding root diseases, which cannot be directly identified through above-ground visual inspection.}
\resizebox{1.0\linewidth}{!}{
\begin{tabular}{>{\centering\arraybackslash}m{1.6cm}
                >{\centering\arraybackslash}m{3cm}
                >{\centering\arraybackslash}m{2.3cm}
                >{\centering\arraybackslash}m{1.7cm}
                >{\centering\arraybackslash}m{2.5cm}
                >{\centering\arraybackslash}m{3cm}
                >{\centering\arraybackslash}m{1.4cm}
                >{\centering\arraybackslash}m{2cm}
                }
\toprule
disease organ&disease category&Wheat Leaf Dataset&Wheat Disease&Wheat Disease Dataset&Wheat Disease Images Small Dataset&WFD2020&WSDD11(Ours) \\
\midrule
all & healthy & $\checkmark$ & $\checkmark$ & $\checkmark$ & $\checkmark$ & $\checkmark$ & $\checkmark$\\
\midrule
\multirow{6}*{leaf} & stripe rust & $\checkmark$ & $\checkmark$ &  & $\checkmark$ & $\checkmark$ & $\checkmark$\\
 & leaf rust &  & $\checkmark$ & $\checkmark$ & $\checkmark$ & $\checkmark$ & $\checkmark$\\
 & leaf blight &  &  &  &  &  & $\checkmark$\\
 & powdery mildew &  &  &  & $\checkmark$ & $\checkmark$ & $\checkmark$\\
 & septoria & $\checkmark$ &  &  & $\checkmark$ & $\checkmark$ & $\checkmark$\\
 & yellow dwarf &  &  & &  &  & $\checkmark$\\
\midrule
\multirow{3}*{head} & fusarium head blight &  &  & $\checkmark$ &  &  & $\checkmark$\\
 & smut &  &  &  &  &  & $\checkmark$\\
 & blast &  &  &  &  &  & $\checkmark$\\
\midrule
stem & stem rust &  &  &  &  & $\checkmark$ & $\checkmark$\\
\midrule
root & crown and root rot &  &  & $\checkmark$ &  &  & \\
\midrule
 & total number & 3 & 3 & 4 & 5 & 6 & 11\\

\bottomrule
\end{tabular}

}
\label{classco}


\end{table*}

Therefore, we curate a comprehensive wheat disease dataset, termed Wheat Surface Disease Dataset 11 (WSDD11). The dataset comprises 6,575 wheat images spanning 11 categories, including one healthy class and ten distinct disease classes corresponding to common wheat diseases. As shown in the Table~\ref{classco}, compared with existing datasets, WSDD11 significantly broadens disease category coverage, providing a more agriculturally meaningful representation of wheat diseases. Our dataset focuses on wheat disease symptoms visible on leaves, heads, and stems, while intentionally excluding root-related diseases that cannot be directly identified through above-ground visual inspection. Specifically, the images were collected from multiple publicly available online sources, encompassing diverse visual manifestations of wheat diseases. To ensure data quality, all images were carefully reviewed and labeled by two annotators and further verified by an expert. To the best of our knowledge, WSDD11 is among the few publicly available wheat disease datasets to simultaneously offer broad coverage of key disease categories and highly reliable annotations, establishing a solid foundation for future research and practical applications in agricultural image analysis.

\begin{figure}[t]          
  
  \centering
  \includegraphics[width=0.7\linewidth]{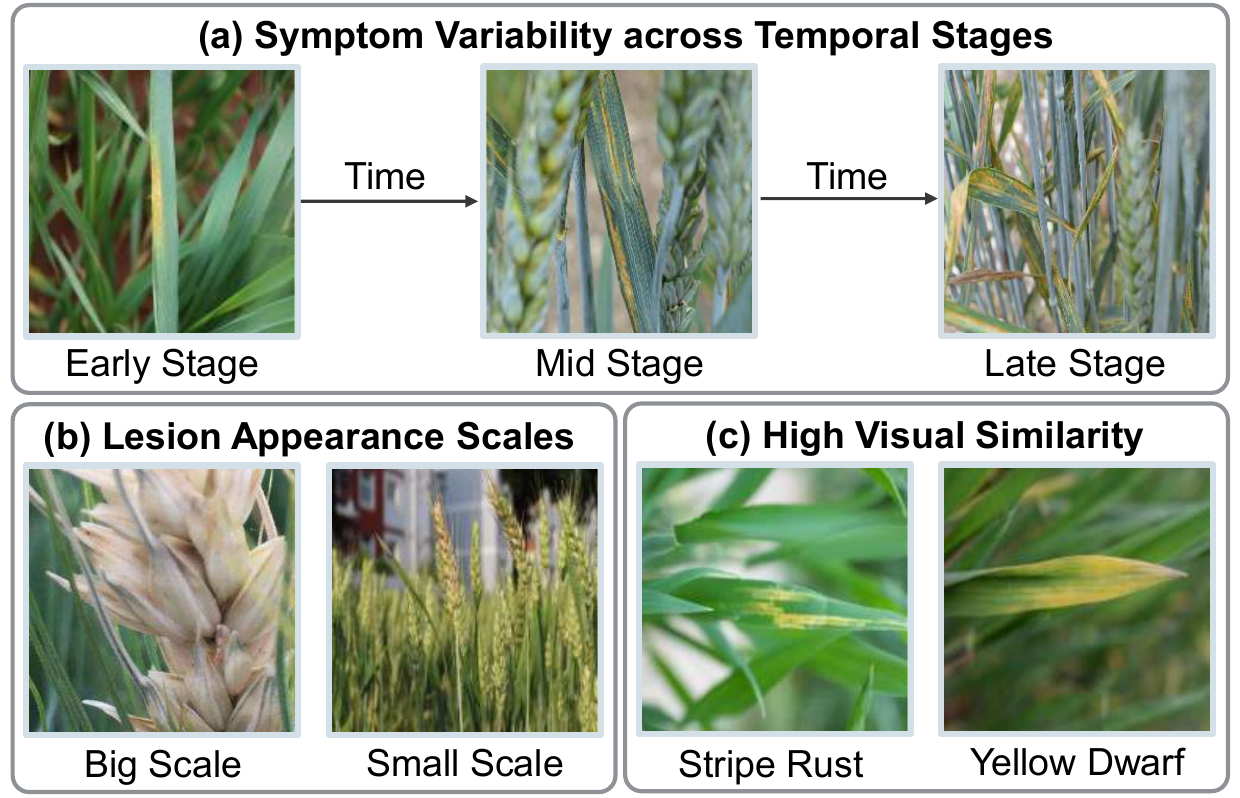}
  \caption{Representative examples from the proposed WSDD11 dataset, highlighting the three major challenges.}
  \label{la}
\end{figure}

Based on observations from our WSDD11 dataset, wheat disease images present three major challenges. (1) \textbf{Symptom variability across temporal stages.} As illustrated in Figure~\ref{la}(a), the visual symptoms of stripe rust vary substantially at different temporal stages, resulting in inconsistent visual cues. (2) \textbf{Large variations in lesion appearance scales.} As shown in Figure~\ref{la}(b), changes in imaging distance lead to scale variations of disease regions, further complicating visual perception. (3) \textbf{High visual similarity among different diseases.} As depicted in Figure~\ref{la}(c), some wheat diseases, such as stripe rust and yellow dwarf, exhibit highly similar color and texture patterns. Collectively, these challenges make purely visual models trained with discrete class labels struggle to simultaneously preserve intra-disease semantic consistency and capture subtle inter-disease distinctions. Motivated by the fact that textual descriptions can clearly characterize disease-specific visual symptoms, we hypothesize that incorporating text-guided knowledge can provide explicit supervision beyond visual appearance, thereby unifying disease-relevant feature representations and enhancing inter-disease discriminability. 

Fortunately, visual-language pretrained models (VLMs), such as CLIP\cite{radford2021learning}, have exhibited remarkable effectiveness in jointly modeling visual and textual representations for recognition tasks. Building upon CLIP’s cross-modal alignment capability, we propose Text-guided Disease Adaptation of CLIP (TGDA-CLIP), a novel framework that leverages textual semantics to enhance disease-specific visual representations. To improve the sensitivity of the CLIP image encoder to wheat disease regions, we incorporate Residual Stage Adapter into the frozen image encoder across multiple stages. In addition, we introduce position-aware learnable text prompts to capture disease-specific semantics, which explicitly guide the feature refinement through cross-modal interaction with patch-level representations extracted by the CLIP image encoder. Specifically, these position-aware learnable text prompts leverage positional encodings to dynamically recalibrate lesion-specific vectors according to the shared lesion patterns present in visual evidence via cross-modal interaction. Notably, the textual prompt corresponding to each input image is unavailable during inference. To bridge this training-inference discrepancy, we design a Global Dual Distillation strategy that transfers the refined disease knowledge back to the original visual branch. This makes the adapted CLIP image encoder acquire both enhanced disease representation capability and implicit text-descriptive capacity. 

The main contributions of this work are summarized as follows:
\begin{itemize}
\item{We introduce Wheat Surface Disease Dataset 11 (WSDD11), a comprehensive wheat disease dataset containing 6,575 images across 11 categories corresponding to common wheat diseases.}
\item{We propose TGDA-CLIP, a novel framework that leverages textual semantics to enhance disease-specific visual representation learning.}
\item{Extensive experiments on WSDD11 and three additional public plant disease datasets demonstrate that TGDA-CLIP consistently outperforms existing state-of-the-art methods.}
\end{itemize}

\section{Related Work}
\subsection{Plant Disease Recognition}
Accurate and timely recognition of plant diseases \cite{george2025past,joseph2023intelligent} is critical for mitigating crop losses and preventing disease spread. Existing multi-plant disease datasets, including PlantVillage \cite{hughes2015open}, PlantDoc \cite{singh2020plantdoc}, and PlantWild \cite{wei2024benchmarking}, have significantly advanced general disease recognition. Notably, PlantVillage is collected under controlled laboratory conditions, while PlantDoc and PlantWild are acquired in real-world environments. In addition, precision agriculture also demands accurate disease identification at the level of individual crops. This has motivated the development of single-crop datasets, such as those for wheat \cite{long2023classification}, apple \cite{thapa2020plant}, and cassava \cite{oyewola2021detecting}, which offer focused resources for crop-specific disease diagnosis. Correspondingly, recent studies on single-crop disease recognition have explored convolutional neural networks (CNNs) \cite{yang2023googlenet, zhang2025classification, waheed2020optimized} to capture local visual patterns and Transformer-based models \cite{chang2024general, srivastava2025agritl} to model global contextual information. For instance, Chang et al. \cite{chang2024general} introduced an EFG module to enhance local representations within a Transformer architecture. 
Despite advances in image-based plant disease recognition, accurate disease identification remains challenging due to intra-disease variations in symptom appearance, visual similarities among different diseases, and image acquisition factors, including complex backgrounds and indistinct symptom boundaries\cite{barbedo2016review,haghighat2025multimodal}. These challenges highlight the limitations of relying exclusively on visual cues, particularly in capturing subtle inter-disease differences while maintaining consistent intra-disease representations. Motivated by this limitation, we introduce textual semantics as a supervisory signal to guide the learning of disease-specific visual representations.

\begin{table*}
\centering
\caption{Overview of the data sources, curation statistics, and acquisition metadata. \textit{Images relabeled} refers to those with corrected disease labels, whereas \textit{images discarded} refers to those excluded due to plant species misidentification, ambiguous symptoms, irrelevant categories, or excessive category representation. \textit{Duplicate images removed} includes within-source duplicates and duplicates of retained images.}
\setlength{\tabcolsep}{2pt}
\resizebox{1.0\linewidth}{!}{
\begin{tabular}{>{\centering\arraybackslash}m{2cm}
                >{\centering\arraybackslash}m{1.3cm}
                >{\centering\arraybackslash}m{2.3cm}
                >{\centering\arraybackslash}m{1.5cm}
                >{\centering\arraybackslash}m{1.5cm}
                >{\centering\arraybackslash}m{1.3cm}
                >{\centering\arraybackslash}m{2.5cm}
                >{\centering\arraybackslash}m{4cm}}
                
\toprule
Original Dataset & Original images & Duplicate images removed & Images relabeled & Images discarded & Images retained & Disease classes contributed&image acquisition metadata \\
\midrule
Wheat Leaf Dataset\footnotemark[1] & 407 & 212 & -- & -- & 195 &stripe rust, healthy& acquisition environment (uncontrolled wheat field); imaging device (Canon EOS 5D Mark III); geographical location (Holeta, Ethiopia) \\
\midrule
Wheat Plant Diseases\footnotemark[4] & 14154 & 6589 & 346 & 4665 & 2900& healthy, smut, stripe rust, blast, leaf rust, stem rust, septoria, fusarium head blight, leaf blight, powdery mildew & --\\
\midrule
WDID\footnotemark[5] & 6658 & -- & -- & 5307 & 1351 & fusarium head blight, healthy, powdery mildew& --\\
\midrule
Dataset-of-DAE-Mask-main\footnotemark[6] & 2166 & 1462 & -- & -- & 704 & powdery mildew, fusarium head blight, stripe rust, yellow dwarf& wheat cultivars (over 200 varieties); imaging devices (smartphones and digital cameras); geographical location (Xianyang, Shaanxi, China); disease development stages (early to late stages); cultivation period (2021–2022); acquisition sites (three experimental bases); weather conditions (sunny and cloudy)  \\
\midrule
Combined Wheat Disease Dataset\footnotemark[7] & 9626 & 8375 & -- & 1053 & 198 & healthy, smut, leaf rust& --\\
\midrule

Yellow Rust Disease in Wheat Database\footnotemark[8] & 5421 & -- & -- & 4847 &574 &stripe rust, healthy& country and geographical location (Turkey, near Haymana, Ankara); acquisition site (experimental cultivation area); cultivation period (October–November 2018)\\
\midrule
Wheat Fungi Dataset\footnotemark[9] & 2412 & 2011 & -- & -- &401 & stripe rust, leaf rust, stem rust&--\\
\midrule
others & -- & -- & -- & -- &252 &  blast, leaf bilght&--\\
\midrule
Total & 40,844 & 18,649 & 346 & 15,872 &6575 & healthy, smut, stripe rust, blast, leaf rust, stem rust, septoria, fusarium head blight, leaf blight, powdery mildew, yellow dwarf&--\\
\bottomrule
\end{tabular}
}
\label{datasource}
\end{table*}

\subsection{Contrastive Language-Image Pretraining}
Contrastive Language-Image Pre-training (CLIP)\cite{radford2021learning}, trained on 400 million image–text pairs via a contrastive objective, equips both image and text encoders with strong representation learning and cross-modal alignment capabilities.  Recent CLIP-based studies improve downstream performance by introducing additional learnable parameters. Prompt-based methods \cite{zhou2022conditional, khattak2023maple, zhou2022learning} optimize textual contexts to enhance vision–language alignment, while feature adaptation approaches\cite{gao2024clip, li2025logits, wu2023feature} incorporate lightweight adapters to recalibrate feature representations. Prototype- and cache-based techniques\cite{udandarao2023sus, zhang2023prompt, zhang2021tip, zhu2023not} exploit stored representations to construct class prototypes. Beyond general-purpose CLIP models, recent studies have increasingly explored vision-language models for plant disease recognition by integrating visual features with textual semantic informationn\cite{wei2024benchmarking,chen2025enhancing,cao2023cucumber,li2026multimodal,zhao2024plantext}. For instance, Cao et al.\cite{cao2023cucumber} proposed an image-text-label framework that measures sample similarity within a unified embedding space for cucumber disease recognition. Chen et al.\cite{chen2025enhancing} combined prompt learning, progressive mixup and CLIP-based dynamic calibration for crop diseases. Despite these advances, existing methods largely rely on image-text similarity or global feature fusion, with limited exploration of disease-specific textual guidance for visual feature refinement. Therefore, we design a text-guided disease refinement module that leverages disease-specific textual semantics to adaptively enhance visual representations.

\subsection{Knowledge Distillation}
Knowledge Distillation (KD)\cite{hinton2015distilling} is originally proposed as a model compression paradigm that transfers the softened output distributions of a large, well-trained teacher network to a compact student model. Beyond its original role in model compression\cite{sanh2019distilbert, jiao2019tinybert, Cristian2006model}, KD has been increasingly adopted in transfer learning to facilitate knowledge transfer across models and tasks. In addition to conventional output-level distillation \cite{yuan2020revisiting}, feature-based and attention-based distillation have been developed to transfer knowledge at different levels. Feature-based distillation \cite{chen2021cross, chen2022knowledge, liu2023function} transfers intermediate feature representations from the teacher to the student, while attention-based distillation \cite{ji2021show, guo2023class} exploits attention information to guide the student in learning more informative and discriminative representations. In this work, to bridge the training-inference discrepancy caused by text prompts, we further extend the concept of KD by transferring text-guided refined knowledge into orginal visual branch.

\section{Wheat Surface Disease Dataset 11}
To facilitate the advancement of wheat disease recognition, we introduce the Wheat Surface Disease Dataset 11 (WSDD11), a comprehensive benchmark that simultaneously offers broad coverage of key disease categories and highly reliable annotations.

\subsection{Data Construction}
\subsubsection{Data Source.} WSDD11 dataset was constructed by integrating multiple publicly available wheat disease datasets, including Wheat Leaf Dataset\footnotemark[1], Wheat Plant Diseases\footnote{https://www.kaggle.com/datasets/kushagra3204/wheat-plant-diseases}, WDID\footnote{https://github.com/houzhs/wdid}, Dataset-of-DAE-Mask-main\footnote{https://github.com/YcZhangSing/Dataset-of-DAE-Mask}, Combined Wheat Disease Dataset\footnote{https://www.kaggle.com/datasets/mkdevolper/kmjjjjjjjjjjjjjjjjjjjjjjm}, Yellow Rust Disease in Wheat Database\footnote{https://www.kaggle.com/datasets/tolgahayit/yellowrust19-yellow-rust-disease-in-wheat}, Wheat Fungi Dataset\footnote{https://www.kaggle.com/datasets/lyxbash/wheat-fungi-dataset} and supplementary images collected from agricultural websites. Notably, the Yellow Rust Disease in Wheat Database\footnotemark[8] encompasses six disease severity levels of stripe rust category, providing a broader representation of symptom progression. We focused on diseases manifested on the visible surfaces of wheat, including heads, leaves, and stems, while excluding root diseases because their symptoms are generally concealed below the soil surface and cannot be directly observed through above-ground visual inspection.

 \subsubsection{Overall Dataset Construction Pipeline.}
As shown in Table~\ref{datasource}, Wheat Plant Diseases\footnotemark[4] contains the largest number of original images among the collected sources and was therefore selected as the initial source for constructing WSDD11. Preliminary inspection revealed substantial redundancy and annotation inconsistencies in this dataset, necessitating an initial data-cleaning process. The curated images were then progressively integrated with those from the other sources. After each integration, the expanded collection underwent another round of curation to remove newly detected duplicates, correct annotation errors, and discard images with incorrect plant species identification, ambiguous disease symptoms, or disease categories outside the scope of this study. Images contributing excessive redundancy within a given disease category were also discarded. The numbers of retained, relabeled, duplicate, and discarded images from each source are summarized in Table~\ref{datasource}. Through this iterative integration and refinement process, WSDD11 was systematically expanded while annotation consistency was improved.
\begin{table*}
\centering
\caption{Comprehensive statistics of WSDD11, including the total number of images contributed by each source, the class-wise distribution of the final dataset, and the source-wise image counts for each disease category.}
\setlength{\tabcolsep}{2pt}
\resizebox{1.0\linewidth}{!}{
\begin{tabular}{>{\centering\arraybackslash}m{2.5cm}
                >{\centering\arraybackslash}m{1.5cm}
                >{\centering\arraybackslash}m{1.5cm}
                >{\centering\arraybackslash}m{1.5cm}
                >{\centering\arraybackslash}m{1.5cm}
                >{\centering\arraybackslash}m{1cm}
                >{\centering\arraybackslash}m{1cm}
                >{\centering\arraybackslash}m{2cm}
                >{\centering\arraybackslash}m{1.5cm}
                >{\centering\arraybackslash}m{1.5cm}
                >{\centering\arraybackslash}m{1.5cm}
                >{\centering\arraybackslash}m{1.5cm}
                >{\centering\arraybackslash}m{0.7cm}}
                
\toprule
 Original Dataset& Healthy & Stripe rust & Leaf rust& Stem rust  &Smut & Blast&Fusarium head blight& Leaf blight & Powdery mildew & Septoria& Yellow dwarf&Total \\
\midrule
Wheat Leaf Dataset\footnotemark[1] &96 & 99 & --& --  &-- & --&--&-- & -- & --& --&195\\
\midrule
Wheat Plant Diseases\footnotemark[4] & 116 & 190 & 229& 248  &137 & 291&330& 172 & 743 & 444& --&2900\\
\midrule
WDID\footnotemark[5] & 564 & -- & --& --  &-- & --&599& -- & 188 & --& --&1351\\
\midrule
Dataset-of-DAE-Mask-main\footnotemark[6] & -- & 117 & --& --  &-- & --&76& -- & 70 & --& 441&704 \\
\midrule
Combined Wheat Disease Dataset\footnotemark[7] & 123 & -- & 7& --  &68 & --&--& -- & -- & --& --&198\\
\midrule

Yellow Rust Disease in Wheat Database\footnotemark[8] & 118 & 456 & --& --  &-- & --&--&-- & -- & --&--& 574\\
\midrule
Wheat Fungi Dataset\footnotemark[9] & -- & 82 & 177& 142  &-- & --&--& -- &--& --& --&401\\
\midrule
others & -- & -- & --& --  &-- & 217&--& 35 & --& --& --&252\\
\midrule
total & 1017 & 944 & 413& 390  &205 &508&1005& 207 & 1001 & 444& 441&6575 \\
\bottomrule
\end{tabular}
}
\label{datazu}
\end{table*}
\begin{figure*}[t]          
  \centering
  \includegraphics[width=1\linewidth]{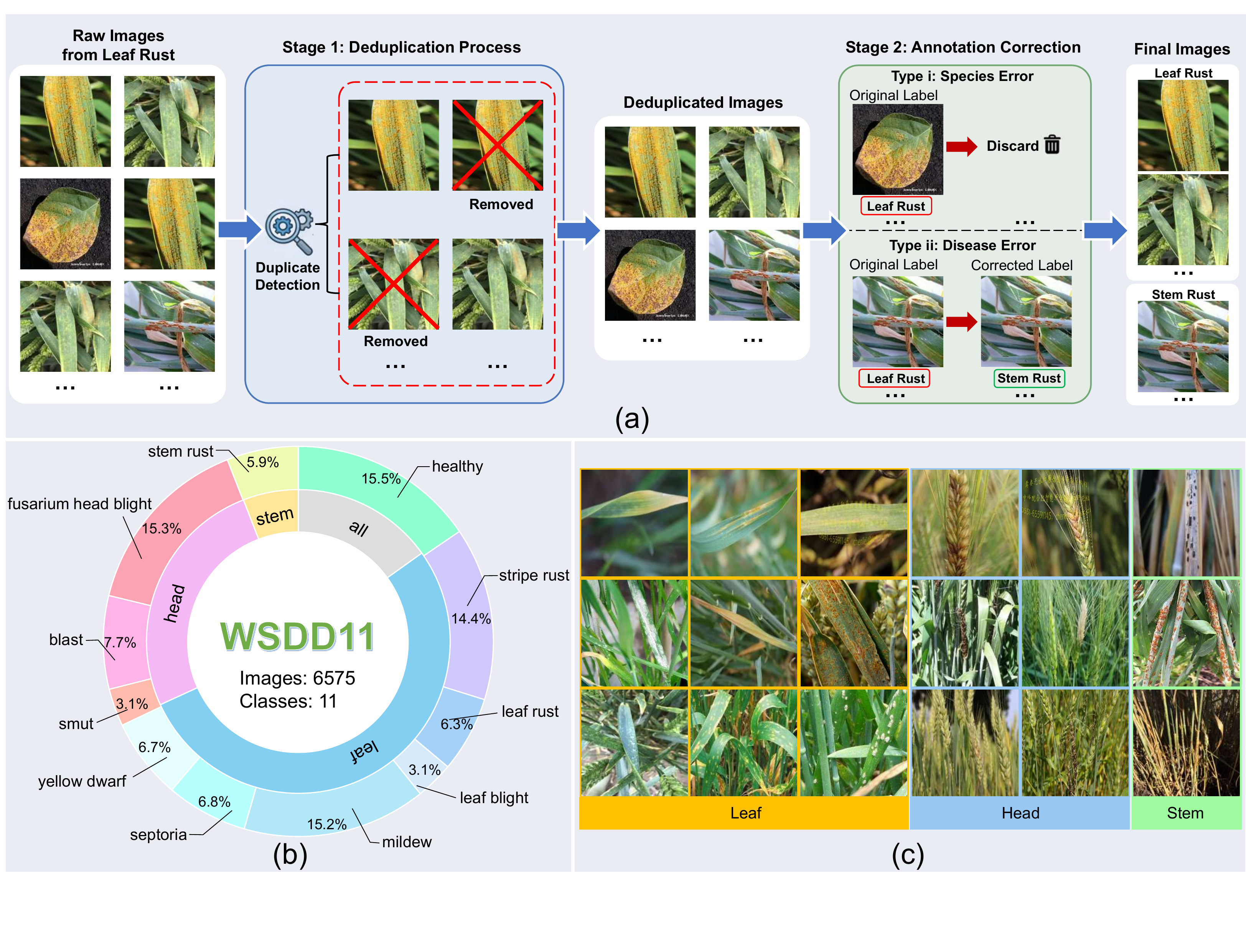}
  \caption{(a) The pipeline of data cleaning.(b) Overview of the statistical distribution of our WSDD11 dataset, comprising one healthy and ten diseased categories.(c) Representative samples from the WSDD11 dataset, illustrating disease symptoms on leaves, heads, and stems, respectively. From top to bottom, the background becomes progressively more complex and the disease lesions appear more widely distributed.}
  \label{ss}
\end{figure*}

\subsubsection{Data Curation.} As illustrated in Fig.~\ref{ss}(a), each round of data cleaning began with the harmonization of disease categories, whereby images were organized according to the class definitions adopted in the original datasets. Subsequently, VisiPics, an automated duplicate detection tool, was employed to identify and remove redundant images, yielding a preliminarily cleaned image collection. The deduplicated images then underwent a systematic annotation verification and correction procedure. Specifically, following a systematic study of the visual characteristics of each wheat disease, two annotators reviewed and corrected the disease labels, with each initially assigned a distinct subset of disease categories. Images with multiple disease symptoms or ambiguous symptoms that could not be reliably assigned to a specific disease category were identified and excluded to maintain clear class definitions and reliable annotations. Upon completing their respective assignments, the two annotators cross-reviewed each other’s annotations to identify and resolve potential misclassifications. Finally, an agricultural expert conducted a comprehensive review to verify and finalize the annotations, focusing on the consistency between assigned labels and visible symptoms, as well as potential mislabeling among diseases with similar symptoms. This quality control procedure helped improve the accuracy and consistency of the disease labels, thereby enhancing the overall reliability of WSDD11.
\subsection{Data Split}

Following the partitioning protocol of Stanford Cars~\cite{krause20133d}, WSDD11 was divided into training and test sets using an approximately 50:50 ratio, while maintaining a roughly balanced class-wise distribution across the two subsets. This ratio suits our fine-grained setting with small classes, as a large test set gives stable per-class evaluation. To further strengthen the reliability of the evaluation protocol and reduce the risk of data leakage, we employed a two-stage strategy that integrates perceptual hash-based duplicate detection with group-aware data partitioning. Specifically, pHash~\cite{zauner2010implementation} was used to identify and remove highly similar images, thereby reducing the likelihood of near-duplicate samples being distributed across the training and test sets. In addition, images exhibiting identifiable visual associations, such as different views of the same plant or photographs sharing similar visual content, were grouped and assigned to the same subset to minimize the risk of correlated samples being split across training and testing. The remaining images, for which no clear visual grouping relationships can be established, were randomly allocated to the training and test sets to achieve an approximately balanced category-wise distribution.

\subsection{Data Description}
As illustrated in Figure~\ref{ss}(b), the finalized WSDD11 dataset consists of 6,575 images spanning 11 categories, including one healthy class and ten representative disease classes that correspond to the most commonly observed wheat diseases in agricultural production. Table~\ref{datazu} summarizes the dataset statistics. Notably, the septoria and yellow dwarf categories are exclusively represented by images from Wheat Plant Diseases\footnotemark[4] and Dataset-of-DAE-Mask-main\footnotemark[6], respectively. The ratio of the largest class to the smallest class is approximately 5 to 1, indicating a moderate degree of class imbalance. In addition, the diseases manifest across different wheat organs, including leaves, heads, and stems. Specifically, stripe rust, leaf rust, leaf blight, powdery mildew, septoria, and yellow dwarf predominantly affect wheat leaves; smut, blast, and Fusarium head blight mainly affect wheat heads; whereas stem rust primarily affects wheat stems. Furthermore, as illustrated in Fig.~\ref{ss}(c), images collected from multiple sources exhibit substantial visual variability in illumination, background complexity, and disease severity.. Such variability broadens the visual characteristics represented in WSDD11, providing a valuable basis for systematically evaluating wheat disease recognition methods. To the best of our knowledge, WSDD11 is among the few publicly available wheat disease datasets that integrate broad coverage of major disease categories with systematically curated annotations, offering a useful benchmark for future research in wheat disease recognition and agricultural image analysis.

\section{Method}

\begin{figure*}[t]          
  \centering
  \includegraphics[width=1\linewidth]{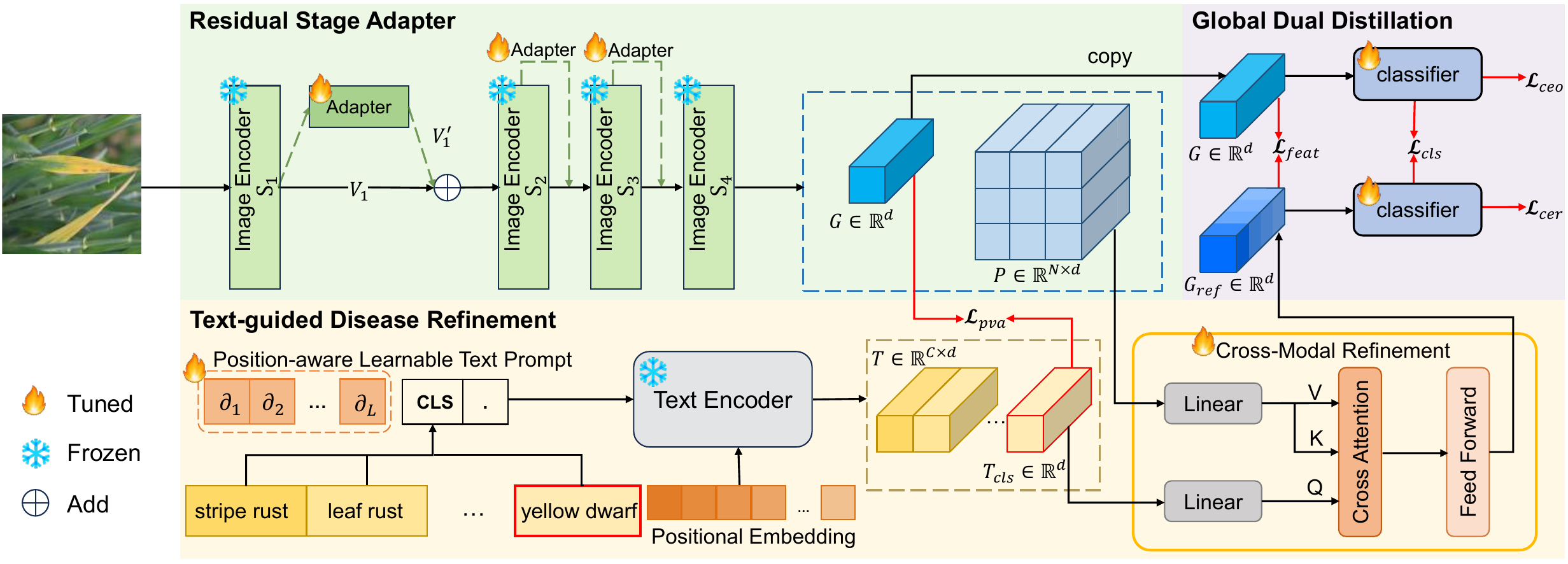}
  \caption{Overall architecture of our baseline TGDA-CLIP.}
  \label{last3}
\end{figure*}

The overall architecture of TGDA-CLIP is illustrated in Figure~\ref{last3}. Our framework comprises three core components: Residual Stage Adapter, Text-Guided Disease Refinement, and Global Dual Distillation. The Residual Stage Adapter is designed to make CLIP image encoder sensitive to disease regions present in wheat images. In addition, Text-Guided Disease Refinement leverages textual semantics to explicitly guide the extraction of disease-specific visual representations. Furthermore, the Global Dual Distillation transfers the refined knowledge back to the adapted CLIP image encoder, endowing it with both disease representation capability and implicit text-informed descriptive capacity.
\subsection{Residual Stage Adapter}
The CLIP image encoder has the strong representational capacity through large-scale pre-training on natural images. However, such representations are not tailored to capture disease cues in wheat images. To enhance its sensitivity to disease regions, we introduce the Residual Stage Adapter (RSA). Instead of modifying the entire backbone, RSA inserts parameter-efficient adapters into the encoder while keeping its original backbone frozen.

Specifically, the CLIP image encoder is organized into four sequential stages S\textsubscript{1}-S\textsubscript{4}. The first three stages output intermediate-stage visual representations $V_s \in \mathbb{R}^{N \times d},\ s \in \{1,2,3\}$, where $N$ denotes the number of image patches and $d$ represents the feature dimension. Each intermediate feature $V_s$ is fed into the corresponding adapter to obtain the adapted representation $V'_s$:
\begin{equation}
    V'_s =\phi(W_s V_s),\ s \in \{1,2,3\},
    \label{eq:1}
\end{equation}
where $W_s \in \mathbb{R}^{d \times d}$ denotes the learnable full-rank parameters of the $s$-th adapter, $\phi()$ is an activation function. Notably, although LoRA-based adaptation introduces low-rank decomposition to reduce parameter overhead, the low-rank updates cannot adequately express the rich visual patterns essential for wheat disease. By contrast, the full-rank stage-wise adapters reconstruct the entire feature space to capture subtle lesions and texture cues, as shown in Table~\ref{SVRA}.

By inserting RSA in a stage-wise manner, the visual encoder is progressively adapted across multiple levels, ranging from low-level color and texture cues to high-level abstract representations. To balance the original and adapted representations, a hyperparameter $\tau$ is applied:
 \begin{equation}
V^{\text{*}}_{s} = \tau V'_s + (1 - \tau) V_s,\ s \in \{1,2,3\}.
\label{eq:2}
\end{equation}
This residual design ensures the CLIP image encoder can be sensitive to disease cues present in images while retaining its original strong representational capacity. The final outputs of the encoder comprise a global [CLS] token $G \in \mathbb{R}^{d}$ and patch-level features $P \in \mathbb{R}^{N \times d}$.

\subsection{Text-Guided Disease Refinement}
Large intra-disease variation and high inter-disease similarity make it difficult for the Transformer-based CLIP image encoder to simultaneously maintain intra-disease semantic consistency and capture subtle inter-disease distinctions. Moreover, the coarse-grained image–text alignment paradigm of CLIP is insufficient for capturing the subtle cues of wheat diseases. To address these limitations, we propose Text-Guided Disease Refinement, which leverages textual semantics to explicitly guide the refinement of visual representations through cross-modal interaction. 

\textbf{Position-aware Learnable Text Prompt.} Traditional CLIP relies on hand-crafted textual templates (e.g., "a photo of a [class]"), which are insufficient for modeling the subtle semantic variations among different wheat disease categories. Therefore, we introduce position-aware learnable text prompts to construct disease-specific textual representations. By incorporating positional embeddings into the learnable prompts, the text embeddings can dynamically recalibrate lesion-specific vectors according to the shared lesion patterns present in visual evidence.

For each wheat disease category (e.g., stripe rust), the class name is first tokenized to obtain the class token via the CLIP tokenizer. We then prepend $L$ learnable prompt vectors to the class token, forming a prompt sequence:
\begin{equation}
  p_{\text{cls}} = (\partial_1, \partial_1, \ldots, \partial_L, \text{Tokenizer}(\text{class})),
  \label{eq:3}
\end{equation}
where $\partial_L$ denotes the $L$-th learnable vector. Importantly, each prompt is associated with a distinct positional embedding, which is then processed by the CLIP text encoder to produce the text embedding:
\begin{equation}
    T_{\text{cls}} = {\text{TextEncoder}}(p_{\text{cls}} \oplus \text{pos}),
    \label{eq:4}
\end{equation}
where $T_{\text{cls}} \in \mathbb{R}^{d}$ represents the embedding of an individual wheat disease class, with $d$ denoting the embedding dimension. Aggregating the embeddings across all $C$ disease categories forms $T \in \mathbb{R}^{C \times d}$. The resulting text embeddings, acting as disease-specific semantics learned from visual evidence via backpropagation, enable our module to focus on disease-specific patches.

\textbf{Cross-Modal Refinement.} Intuitively, image patches that correspond to the textual semantics of a specific disease should exert greater influence on constructing the global representation, since they provide the most discriminative cues guided by the associated disease description. To achieve this, we propose the Cross-Modal Refinement (CMR) module, which leverages textual prompts to explicitly inform the model about the most semantically relevant regions within the image. In contrast to intra-modal self-attention that merely captures dependencies among visual patches, CMR introduces a text-guided cross-attention mechanism to align disease-specific textual semantics with local image regions.

Formally, during training, the ground-truth label $y$ of each input image is employed to identify the corresponding disease-specific textual embedding \(T_y \in \mathbb{R}^{d}\) from the complete set of learnable text embeddings \(T \in \mathbb{R}^{C \times d}\), formulated as $T_y = T[y] \in \mathbb{R}^{d}$. The selected textual embedding $T_y$,  together with the patch-wise visual embeddings \(P \in \mathbb{R}^{N \times d}\) extracted by the visual encoder, is subsequently fed into the CMR module, which is formulated as follows:
\begin{equation}
Q = W_Q T_{\text{y}}, \quad K = W_K P, \quad V = W_V P,
\label{eq:5}
\end{equation}

\begin{equation}
    \text{CrossAtt}(Q, K, V) = \text{Softmax} \left( \frac{QK^T}{\sqrt{d_k}} \right) V,
    \label{eq:6}
\end{equation}
\begin{equation}
   G_{\text{ref}} = \text{Feedforward}(\text{CrossAtt}(Q, K, V))
   \label{eq:7}
\end{equation}
where $W_Q, W_K, W_V \in \mathbb{R}^{d \times d}$ are learnable linear projection that transform the textual embedding into the query space and the patch-wise features into the key and value spaces, respectively. Here, $d_k$ denotes the dimension of the key vectors used for scaling. The output $G_{\text{ref}} \in \mathbb{R}^{d}$ represents the refined global representation, where disease-specific regions are selectively emphasized while non-informative background patterns are effectively suppressed.

To further enhance the alignment between textual prompt and visual representation, we introduce a prompt-vision alignment loss:
\begin{equation}
\mathcal{L}_{pva} = -\sum_{i=1}^{C} y_i \cdot \log \frac{\exp(\text{sim}(G, T^i))}{\sum_{j=1}^{C} \exp(\text{sim}(G, T^j)))},
\label{eq:8}
\end{equation}
where $\text{sim}(\cdot,\cdot)$ denotes the cosine similarity between visual and textual embeddings, $y_i$ is the  $i$-th class label and $T^i$ represents the textual embeddings of the $i$-th class. $\mathcal{L}_{pva}$ encourages the global visual representation $G$ to be semantically close to its corresponding textual prompt while being distinct from other class embeddings, thereby strengthening cross-modal consistency.

\subsection{Global Dual Distillation}
During training, the ground-truth label of each input image is used to select the corresponding disease-specific text embedding, which guides the cross-modal refinement module in refining the global visual representation with disease-specific semantic information. However, during inference, the absence of ground-truth label prevents the construction of such prompt, thereby hindering the acquisition of refined features. To address this training-inference discrepancy, we propose a Global Dual Distillation(GDD) strategy, which transfers the disease-specific knowledge from the refined global feature $G_{\text{ref}}$ to the original global feature $G$ produced by the image encoder at the feature and classifier levels.

Specifically, the distillation is carried out from two complementary perspectives. At the feature level, $G_{\text{ref}}$ acts as the teacher and $G$ as the student. Their distributions are aligned via Kullback–Leibler (KL) divergence:
\begin{equation}
   \mathcal{L}_{\text{feat}} = \text{KL} \left( \sigma \left( G_{\text{ref}} \right) \, \| \, \sigma \left( G  \right) \right),
   \label{eq:9}
\end{equation}

where $\sigma(\cdot)$ denotes the Softmax function, applied along the feature dimension to transform global feature embeddings into normalized response distributions. These distributions characterize the relative activation strengths across feature dimensions, thereby capturing disease-related variations in feature responses. Through this distribution-level alignment, the original global feature is encouraged to incorporate disease-specific cues encoded in the refined feature. At the classifier level, both $G_{\text{ref}}$ and $G$ are fed into different classifier to obtain softened predictions, with the refined branch providing soft targets to guide the original branch:
\begin{equation}
    \mathcal{L}_{\text{cls}} = \text{KL} \left( \sigma \left( f_{ref}(G_{\text{ref}}) \right) \, \| \, \sigma \left( f_{org}(G) \right) \right),
    \label{eq:10}
\end{equation}
where $f(\cdot)$ denotes the classifier. This ensures that the original global feature $G$ not only aligns with the refined feature in the latent space but also produces class-level predictions consistent. The overall dual-path distillation objective is formulated as:
\begin{equation}
    \mathcal{L}_{dpd} = \mathcal{L}_{\text{feat}} + \alpha \mathcal{L}_{\text{cls}}, 
    \label{eq:11}
\end{equation}
where $\alpha$ denotes a balancing hyper-parameter that controls the contribution of the classifier-level distillation term.

\subsection{Optimization and Inference}
During training, each branch of the model is simultaneously optimized in parallel with the dual-path distillation framework to ensure accurate class predictions. Specifically, we employ cross-entropy loss for both the original and the refined branches:
\begin{equation}
\mathcal{L}_{ceo} = - \sum_{i=1}^{C} y_i \log \sigma \big( f_{org}(G) \big)_i,
\label{eq:12}
\end{equation}
\begin{equation}
\mathcal{L}_{cer} = - \sum_{i=1}^{C} y_i \log \sigma \big( f_{ref}(G_{\text{ref}}) \big)_i.
\label{eq:13}
\end{equation}

The overall training objective for TGDA-CLIP is thus defined as the combination of the prompt-vision alignment loss, dual-path distillation loss, and the branch-wise cross-entropy losses:
\begin{equation}
\mathcal{L} = \mathcal{L}_{pva} + \mathcal{L}_{dpd} + \mathcal{L}_{ceo} + \mathcal{L}_{cer}.
\label{eq:14}
\end{equation}

At inference time, the model’s predictions are obtained solely from the global features extracted by the adapted CLIP image encoder, which also acquires an implicit text-descriptive capacity via Global Dual Distillation.


\begin{table}
\centering
\caption{The experimental settings for baseline comparisons, including input resolution, number of training epochs, and data augmentation strategies. TransFG is trained by steps, with 10,000 steps corresponding to approximately 49 epochs, calculated as $\text{epochs} = \text{num\_steps}/\lceil N/B \rceil$, where $N=3,288$ and $B=16$.
}
\label{base}
\begin{tabular}{ccc >{\centering\arraybackslash}m{4cm}}
\toprule
Method & input resolution & epochs  & data augmentation \\
\midrule
 EFG-ViT/B\cite{chang2024general}  & 224& 100& Random Horizontal Flip\\
\midrule
 rE-GoogLeNet\cite{yang2023googlenet}  & 224& 100& Random Horizontal Flip\\
\midrule
CBAM-DBIRNet\cite{zhang2025classification}& 224& 100& Random Horizontal Flip\\ 
\midrule
ABC-Norm \cite{hsu2023abc} & 448& 200& Random Horizontal Flip; Random Rotation\\
\midrule
TransFG \cite{he2022transfg} & 448& 49 & Random Horizontal Flip \\
\midrule
 MPSA\cite{wang2024multi}  & 384  & 50 &Random Gaussian blurring; Random Adjust Sharpness\\
\midrule
LP++\cite{huang2024lp++}  & 224& 300& Random Horizontal Flip\\
\midrule
CoOp\cite{zhou2022learning}   & 224& 200& Random Horizontal Flip\\
\midrule
 CLIP-Adapter\cite{gao2024clip}   & 224& 200& Random Horizontal Flip\\
\midrule
Tip-Adapter-F \cite{zhang2021tip}    & 224& 30& Random Horizontal Flip\\
\midrule
 LDC \cite{li2025logits}  & 224& 50& Random Horizontal Flip\\
\midrule
 MVPDR\cite{wei2024benchmarking}  & 224& 30& Random Horizontal Flip\\
\midrule
TGDA-CLIP (ours)  & 224& 30& --\\

\bottomrule
\end{tabular}
\end{table}

\section{Experiments}
\subsection{Experiment Setups}
\subsubsection{Datasets} Experiments are conducted on two single-crop disease datasets and two multi-species disease benchmarks. 
The single-crop datasets include our wheat dataset WSDD11 and the public apple dataset PlantPathology Apple \cite{thapa2020plant}, 
while the multi-species benchmarks consist of PlantDoc \cite{singh2020plantdoc} and PlantWild \cite{wei2024benchmarking}. 
These public datasets are primarily collected under real-world field conditions. Our WSDD11 dataset comprises 6,575 images across 11 categories, with 3,288 images allocated to the training set and 3,287 to the test set, maintaining an approximately balanced distribution within each category. The PlantPathology Apple dataset includes 3,642 images across 4 disease classes in total, where 1,821 images are labeled. Only the labeled subset is  used in our experiments with a 1:1 train–test split. PlantDoc includes 2,598 images covering 13 species and 27 disease types, whereas PlantWild contains 18,542 images spanning 89 diseases. For both multi-species datasets, we adopt the official data split protocols to ensure consistent and fair evaluation. All methods are evaluated using identical training and test splits across the four datasets.

\subsubsection{Evaluation Protocols} Following standard evaluation protocols for classification tasks, we adopt Accuracy (Acc) as the primary metric to assess overall performance. To further account for false positives and false negatives, Macro Precision (M-P) and Macro Recall (M-R) are employed. 
Additionally, the Macro F1-score (M-F1), defined as the harmonic mean of M-P and M-R, is reported to provide a balanced assessment of model performance.

\subsubsection{Implementation Details} We employ the pre-trained CLIP ViT-L/14 as the backbone and resize all input images to 224×224. Notably, the parameters of the CLIP model are kept frozen during training. The image encoder consists of 24 layers organized into four stages. The model is trained using the Adam optimizer with a batch size of 16 for 30 epochs. TGDA-CLIP comprises 440.23M parameters, of which 12.62M are trainable. At inference, only the adapted image encoder and its classifier are used. On a single RTX 4090 GPU, the average processing time is approximately 7.57 ms per image for training and 1.08 ms per image for inference. For the baselines, input resolution, training epochs and data augmentation follow their official implementations and are summarized in Table~\ref{base}. Notably, TGDA-CLIP uses the lowest resolution, the fewest epochs and no data augmentation. All CLIP-based baselines share the same CLIP ViT-L/14 backbone.

\begin{table}
\centering
\caption{Contribution of the component in our framework. The framework includes Residual Stage Adapter (RSA), Position-Aware Learnable Text Prompt (PLTP), Cross-Modal Refinement (CMR), and Global Dual Distillation (GDD). }
\label{component}
\begin{tabular}{c  c  c  c c c}
\toprule
baseline & RSA & PLTP& CMR& GDD & Acc \\
\hline
$\checkmark$& & & & & $77.78\pm 0.14$\\

$\checkmark$& $\checkmark$& & & &$80.80\pm 0.97$ \\

$\checkmark$& $\checkmark$&$\checkmark$ & & & $84.16\pm 0.26$\\

$\checkmark$& $\checkmark$& & $\checkmark$& & $78.02\pm 0.73$\\
$\checkmark$& $\checkmark$& & $\checkmark$& $\checkmark$& $79.70\pm 0.61$\\
$\checkmark$& $\checkmark$& $\checkmark$& $\checkmark$& & $84.51\pm 0.73$\\
$\checkmark$& $\checkmark$& $\checkmark$&$\checkmark$ & $\checkmark$& $\mathbf{85.35 \pm 0.83}$\\
\bottomrule
\end{tabular}

\end{table}

\subsection{Ablation Studies}
Extensive ablations are carried out on our proposed WSDD11 dataset, with classification accuracy used as the evaluation metric. All evaluation metrics are reported as the mean ± standard deviation over five independent runs with different random seeds.

\subsubsection{Contribution of the Components in Our Framework} 
As shown in Table~\ref{component}, we conduct ablation experiments to evaluate the contributions of the proposed components. CLIP Linear-Probing\cite{radford2021learning} serves as the baseline, achieving 77.78\% accuracy. Incorporating the RSA yields a 3.02\% improvement, enhancing the sensitivity of the pre-trained CLIP model to wheat disease characteristics. Furthermore, introducing the Position-Aware Learnable Text Prompt (PLTP) with similarity-based classification yields a substantial performance gain, demonstrating that textual information can effectively enhance visual representations. To further examine Cross-Modal Refinement(CMR), we first use the text embeddings of all disease categories as queries to aggregate category-specific visual features and select the highest-probability category as the prediction. This strategy yields only a marginal improvement, possibly because independent class-wise predictions do not explicitly capture inter-class competition. We therefore use the text embedding of the ground-truth category as the CMR query during training, which aggregates disease-relevant visual information into a unified discriminative representation. Since the ground-truth label is unavailable at inference, we introduce Global Dual Distillation to transfer disease-specific knowledge from the text-guided branch to the visual branch, enabling image-only inference. Combining CMR and GDD improves accuracy by 1.19\% over the PLTP-only configuration, demonstrating their complementary contributions. Finally, to distinguish the contribution of textual semantics from additional label-dependent supervision, we replace PLTP with randomly initialized label embeddings. This substitution reduces accuracy from 84.51\% to 78.02\% without GDD. A similar degradation of 5.65\% is observed when GDD is retained. These results highlight the contribution of text-guided semantic information beyond category-level supervision, particularly in providing discriminative guidance for recognizing visually similar wheat diseases.

\begin{table}
\centering
\caption{Effectiveness of various losses.}
\label{loss}
\begin{tabular}{c  c  c  c c c}
\toprule
$\mathcal{L}_{ceo}$ & $\mathcal{L}_{cer}$ & $\mathcal{L}_{feat}$ & $\mathcal{L}_{cls}$ & $\mathcal{L}_{pva}$ &Acc \\
\hline
$\checkmark$& & & & &$80.80 \pm 0.97$\\

$\checkmark$& $\checkmark$& $\checkmark$& & &$81.61 \pm 0.66$\\
$\checkmark$& $\checkmark$& &$\checkmark$ & &$81.61 \pm 0.25$\\
$\checkmark$& $\checkmark$&$\checkmark$ & $\checkmark$& &$83.00 \pm 0.85$\\
$\checkmark$& $\checkmark$&$\checkmark$ & $\checkmark$& $\checkmark$&$\mathbf{85.35 \pm 0.83}$\\
\bottomrule
\end{tabular}

\end{table}

\begin{table}
\centering
\caption{Importance of Position-Aware Learnable Text Prompts.}
\label{prompt}
\begin{tabular}{cc}
\toprule
Method & Acc (\%) \\
\midrule
Position-Aware Learnable Text Prompt & $\mathbf{85.35 \pm 0.83}$ \\
w/o Position & $84.36 \pm 0.80$ \\
\bottomrule
\end{tabular}
\end{table}

\subsubsection{Effectiveness of Various Losses} Table~\ref{loss} summarizes the performance obtained under different loss configurations. When only the cross-entropy loss in the original branch ($\mathcal{L}_{ceo}$) is employed, the model reduces to a frozen CLIP image encoder equipped with the RSA, achieving the lowest accuracy of 80.80\%. This relatively low performance may be attributed to the absence of disease-specific knowledge transferred from the text-guided branch. Similarly, applying feature-level distillation ($\mathcal{L}_{feat}$) or classifier-level distillation ($\mathcal{L}_{cls}$) in isolation proves insufficient for effective knowledge transfer. When these two losses are combined, the accuracy increases by 2.20\%, highlighting their complementary effects. Notably, the cross-entropy loss in refined branch ($\mathcal{L}_{cer}$) cannot operate independently, as it merely guides the refinement branch to learn accurate representations for subsequent distillation into the original branch. Furthermore, the prompt–vision alignment loss ($\mathcal{L}_{pva}$) enhances semantic consistency between textual prompts and visual features, yielding more discriminative features and further improving overall performance.



\subsubsection{Importance of the Position-aware Learnable Text Prompt} As shown in Table~\ref{prompt}, removing positional embeddings from the learnable text prompts results in a 0.99\% performance drop. Without positional information, the prompt tokens become indistinguishable to the self-attention mechanism, leading to nearly uniform and symmetric aggregation during text encoding. Consequently, the resulting text embedding represents an averaged disease concept that lacks spatially sensitive semantic factors, limiting its ability to selectively activate disease-relevant visual patches and weakening disease-specific representation learning.

\subsection{Comparisons with the State-of-the-Arts}
We perform comparative experiments against state-of-the-art (SOTA) methods, including both uni-modal visual recognition models and CLIP-based classification architectures. All evaluation metrics are reported as the mean ± standard deviation over five independent runs with different random seeds.

\subsubsection{Uni-Modal Visual Recognition Results} As summarized in Table~\ref{fine-grain}, we evaluate and compare different methods from three perspectives on the PlantPathology Apple dataset and our proposed WSDD11 dataset: (1) specialized plant disease recognition models, (2) general detail-oriented classification approaches, and (3) our proposed TGDA-CLIP. Across all benchmarks, TGDA-CLIP consistently achieves the highest overall performance, demonstrating its robustness and adaptability in recognizing subtle visual variations among disease categories under textual guidance. Notably, traditional plant disease models like EFG-ViT/B \cite{yang2023googlenet} suffer from a substantial decline on both datasets. This is primarily attributed to their dependence on abundant labeled training data, whereas both the apple and wheat disease datasets suffer from limited sample availability in several categories, hindering effective feature learning. Similarly, general detail-oriented approaches, capturing subtle visual differences, are not explicitly designed to model plant lesion characteristics or handle complex backgrounds. Among them, MPSA \cite{wang2024multi} achieves the highest performance within detail-oriented approaches. Although its performance is comparable to that of our TGDA-CLIP on the PlantPathology Apple dataset, with a marginal difference of only 0.23\%, TGDA-CLIP demonstrates a more substantial advantage on WSDD11, outperforming MPSA by 3.11\%. These results clearly demonstrate the superior effectiveness of TGDA-CLIP in leveraging textual semantics to enhance discriminative visual representation learning, ultimately achieving more accurate differentiation of highly similar disease symptoms than existing methods.

\begin{table*}
\normalsize
    \centering
    \caption{Classification results of state-of-the-art specialized plant disease models and fine-grain visual classification methods on PlantPathology Apple and our WSDD11 datasets.}
    \label{fine-grain}
    \resizebox{1.0\linewidth}{!}{
    \begin{tabular}{c !{\vline width 0.8pt} c|c|c|c !{\vline width 0.8pt} c|c|c|c}
        \toprule
        \multirow{2}*{Methods}  & \multicolumn{4}{c!{\vline width 0.8pt}}{\textit{PlantPathology Apple}}  & \multicolumn{4}{c}{\textit{WSDD11}} \\
        
         & Acc & M-P & M-R & M-F1 & Acc & M-P & M-R & M-F1  \\
        \toprule
         EFG-ViT/B\cite{chang2024general} & 77.41 $\pm$ 1.39 & 58.42 $\pm$ 1.08 & 61.19 $\pm$ 1.04& 59.52 $\pm$ 1.07& 49.19 $\pm$ 0.93 &44.62 $\pm$ 1.47&44.00 $\pm$ 1.64 &42.38 $\pm$ 1.18 \\
         CBAM-DBIRNet\cite{zhang2025classification} & 87.75 $\pm$ 0.40& 80.70 $\pm$ 1.74 & 74.06 $\pm$ 0.98 & 75.15 $\pm$ 0.80& 56.92 $\pm$ 0.99 &53.76 $\pm$ 1.27 &54.27 $\pm$ 1.52&52.72 $\pm$ 1.19\\
         rE-GoogLeNet\cite{yang2023googlenet} & 91.42 $\pm$ 0.36  & 83.24 $\pm$ 0.38  & 78.59 $\pm$ 0.96 & 79.89 $\pm$ 0.98& 59.50 $\pm$ 0.98& 58.01 $\pm$ 1.36& 57.78 $\pm$ 1.63 & 55.93 $\pm$ 1.23\\
         
         \midrule
         ABC-Norm \cite{hsu2023abc} & 95.42 $\pm$ 0.12 &  88.89 $\pm$ 1.03& 86.37 $\pm$ 1.61& 87.30 $\pm$ 1.17  & 77.59 $\pm$ 0.19 & 76.39 $\pm$  0.29& 80.74 $\pm$ 0.11& 76.06 $\pm$ 0.21 \\
         TransFG \cite{he2022transfg} & 96.09 $\pm$ 0.10&  92.50 $\pm$ 0.87& 87.77 $\pm$ 1.13& 89.53 $\pm$ 0.68 & 81.36 $\pm$ 0.39& 80.98 $\pm$ 0.58 & 83.05 $\pm$ 0.51 & 79.85 $\pm$0.38\\
         MPSA\cite{wang2024multi} & 96.56 $\pm$ 0.13& 93.11 $\pm$ 0.56 & 86.97 $\pm$ 0.58& 89.14 $\pm$ 0.38& 82.24 $\pm$ 0.32& 83.17 $\pm$ 0.35 & 84.72 $\pm$ 0.41 & 81.83 $\pm$ 0.41 \\
         \midrule
         TGDA-CLIP (ours) & \textbf{96.79 $\pm$ 0.29} & \textbf{93.17 $\pm$ 0.82} & \textbf{89.35 $\pm$ 1.14} & \textbf{90.87 $\pm$ 0.77} &
          \textbf{85.35 $\pm$ 0.83 } & \textbf{84.04 $\pm$ 0.91 } & \textbf{86.25 $\pm$ 0.74 } & \textbf{84.51 $\pm$ 0.77 }\\
        
         \bottomrule
    \end{tabular}
    }

\end{table*}

\begin{table*}
\normalsize
    \centering
    \caption{Classification results of state-of-the-art CLIP-based methods on PlantDoc, PlantWild and our proposed WSDD11 datasets.}
    \resizebox{1.0\linewidth}{!}{
     \begin{tabular}{c !{\vline width 0.8pt} c|c|c|c !{\vline width 0.8pt} c|c|c|c !{\vline width 0.8pt} c|c|c|c}
        \toprule
        \multirow{2}*{Methods}  & \multicolumn{4}{c!{\vline width 0.8pt}}{\textit{PlantDoc}}  & \multicolumn{4}{c!{\vline width 0.8pt}}{\textit{PlantWild}}  & \multicolumn{4}{c}{\textit{WSDD11}} \\
        
         & Acc & M-P & M-R & M-F1 & Acc & M-P & M-R & M-F1 & Acc & M-P & M-R & M-F1 \\
        \toprule
         LP++\cite{huang2024lp++} & 72.48 $\pm$ 0.66 & 73.16 $\pm$ 0.89 & 72.09 $\pm$ 0.66  & 70.99 $\pm$ 0.69  & 67.27 $\pm$ 0.17 & 63.32 $\pm$ 0.19 & 64.32 $\pm$ 0.23 & 63.44 $\pm$ 0.21 & 67.08 $\pm$ 0.36 & 66.72 $\pm$ 0.36 & 70.13 $\pm$  0.23& 66.61 $\pm$ 0.30\\
         CoOp\cite{zhou2022learning} & 72.20 $\pm$ 1.07 & 71.03 $\pm$ 1.30 & 71.00 $\pm$ 0.90 & 69.23 $\pm$ 1.09 & 60.85 $\pm$ 0.65 &60.86 $\pm$ 1.30 &58.87 $\pm$ 0.93 &56.89 $\pm$ 0.38  & 72.39 $\pm$ 1.39 & 73.48 $\pm$ 1.25 & 72.97 $\pm$ 1.44 & 71.80 $\pm$ 1.12 \\
         CLIP-Adapter\cite{gao2024clip} & 64.32 $\pm$ 0.28  & 62.05 $\pm$ 1.50 & 62.99 $\pm$ 0.19 & 58.88 $\pm$ 0.56 & 64.62 $\pm$ 0.12 &64.59 $\pm$ 0.21 &62.39 $\pm$ 0.18 &60.69 $\pm$ 0.20  & 73.12 $\pm$ 0.28 & 73.32 $\pm$ 0.21 & 73.80 $\pm$ 0.34 & 72.60 $\pm$ 0.26\\
         LDC \cite{li2025logits} & 75.42 $\pm$ 0.85 &  76.10 $\pm$ 0.97 & 74.50 $\pm$ 1.00& 74.09 $\pm$ 0.95  & 76.96 $\pm$  0.14 & 74.73 $\pm$ 0.25 & 73.80 $\pm$ 0.22  & 73.77 $\pm$ 0.20  & 79.76 $\pm$ 0.21 & 79.67 $\pm$ 0.32 & 80.31 $\pm$ 0.33  &  78.64 $\pm$ 0.23 \\
         Tip-Adapter-F \cite{zhang2021tip} &67.37 $\pm$ 1.88  &  70.10 $\pm$ 1.24 & 67.14 $\pm$ 1.81 & 67.13 $\pm$ 1.55 & 71.38 $\pm$ 0.25  & 69.93 $\pm$ 0.43  & 67.86 $\pm$ 0.30 & 68.38 $\pm$ 0.36  & 76.09 $\pm$ 0.44 & 77.13 $\pm$ 0.91  & 79.06 $\pm$ 0.70  &  75.89 $\pm$ 0.78\\
         
         MVPDR\cite{wei2024benchmarking} & 75.25 $\pm$ 0.38 &75.76 $\pm$ 0.74 & 74.70 $\pm$ 0.71 &72.48 $\pm$ 1.04 & 75.87 $\pm$ 0.14  & 74.23 $\pm$ 0.19& 72.81 $\pm$ 0.25 & 72.68 $\pm$ 0.26  & 76.76 $\pm$ 0.32 & 77.65 $\pm$ 0.32 & 79.81 $\pm$ 0.27 & 76.81 $\pm$ 0.23 \\
         
         TGDA-CLIP (ours) & \textbf{77.71 $\pm$ 0.99} & \textbf{78.66 $\pm$ 0.68} & \textbf{77.15 $\pm$ 0.71} & \textbf{76.46 $\pm$ 0.83} & \textbf{77.24 $\pm$ 0.23 } & \textbf{75.89 $\pm$ 0.58 } & \textbf{73.98 $\pm$ 0.38} & \textbf{74.08 $\pm$ 0.37} & \textbf{85.35 $\pm$ 0.83 } & \textbf{84.04 $\pm$ 0.91 } & \textbf{86.25 $\pm$ 0.74 } & \textbf{84.51 $\pm$ 0.77 }\\
         
         \bottomrule
    \end{tabular}
    }
    \label{CLIP-based}
\end{table*}

\subsubsection{CLIP-based Classification Results} Table~\ref{CLIP-based} reports the comparative performance of TGDA-CLIP and several representative CLIP-based approaches on two widely-used multi-plant disease benchmarks (PlantDoc and PlantWild), as well as our newly proposed WSDD11 dataset. The compared evaluated methods can be categorized into four groups: (1) linear-probing paradigms such as LP++ \cite{huang2024lp++}, (2) prompt-learning strategies exemplified by CoOp \cite{zhou2022learning}, (3) adapter-based architectures including CLIP-Adapter \cite{gao2024clip} and LDC \cite{li2025logits}, and (4) prototype- or cache-driven models such as Tip-Adapter-F \cite{zhang2021tip} and MVPDR \cite{wei2024benchmarking}.
Across all benchmarks, TGDA-CLIP achieves the highest overall performance. In particular, it surpasses the state-of-the-art plant disease recognition method MVPDR \cite{wei2024benchmarking} by 2.46\%, 0.85\%, and 8.59\% in accuracy on PlantDoc, PlantWild, and WSDD11, respectively, demonstrating its strong capability in handling diverse and complex agricultural scenarios. Moreover, TGDA-CLIP yields substantial improvements in macro precision, macro recall, and macro F1-score, providing further evidence of its superior ability to mitigate class imbalance and enhance recognition reliability for visually similar disease categories.

\begin{table}
\centering
\caption{Per-class Precision, Recall, and F1-score of our proposed method on WSDD11 dataset.}
\label{percls}
\begin{tabular}{cccc>{\centering\arraybackslash}m{2.5cm}}
\toprule
Class & Precision & Recall & F1-score &  Number of Training Images \\
\midrule
Healthy  & $90.73 \pm 1.97$& $92.70 \pm 1.80$& $91.67 \pm 0.96$ & 510\\
\midrule
Stripe rust  & $92.90 \pm 3.57$& $69.58 \pm 8.68$& $79.07 \pm 4.17$ &472\\
\midrule
Leaf rust  & $58.94 \pm 7.74$& $ 74.98\pm 6.26$& $65.42 \pm 3.39$&206 \\
\midrule
Stem rust & $ 81.45\pm 4.15$& $87.69 \pm 2.86 $& $ 84.36\pm 2.28$& 195\\
\midrule
Smut & $ 92.03\pm 4.49$& $ 83.14\pm 2.43$& $ 87.27\pm 2.15$&103 \\
\midrule
 Blast  & $73.75 \pm 3.11$& $ 91.50\pm 1.38$& $81.64 \pm 2.13$ &254\\
\midrule
Fusarium head blight   & $91.21 \pm1.11 $& $ 82.35\pm 1.91$& $ 86.54\pm 1.06$& 502\\
\midrule
Leaf blight   & $72.45 \pm7.01 $& $ 85.05\pm 2.92$& $77.93 \pm3.05 $& 104\\
\midrule
Powdery mildew   & $92.70 \pm 2.43 $& $85.11 \pm 2.00 $& $ 88.72\pm 1.73$&500 \\
\midrule
Septoria    & $89.71 \pm1.71 $& $ 96.76\pm 3.24$& $ 93.09 \pm 2.28$&222 \\
\midrule
Yellow dwarf & $ 88.56\pm1.43 $& $ 99.91\pm 0.18 $& $ 93.88\pm 0.79$ &220\\
\midrule
Macro avg & $ 84.04\pm0.91 $& $ 86.25\pm 0.74 $& $ 84.51\pm 0.77$ &3288\\

\bottomrule
\end{tabular}
\end{table}

\subsection{Discussion}
\subsubsection{Per-Class Performance Analysis and Confusion Matrix} 
\begin{figure}[t]          
  \centering
  \includegraphics[width=0.9\linewidth]{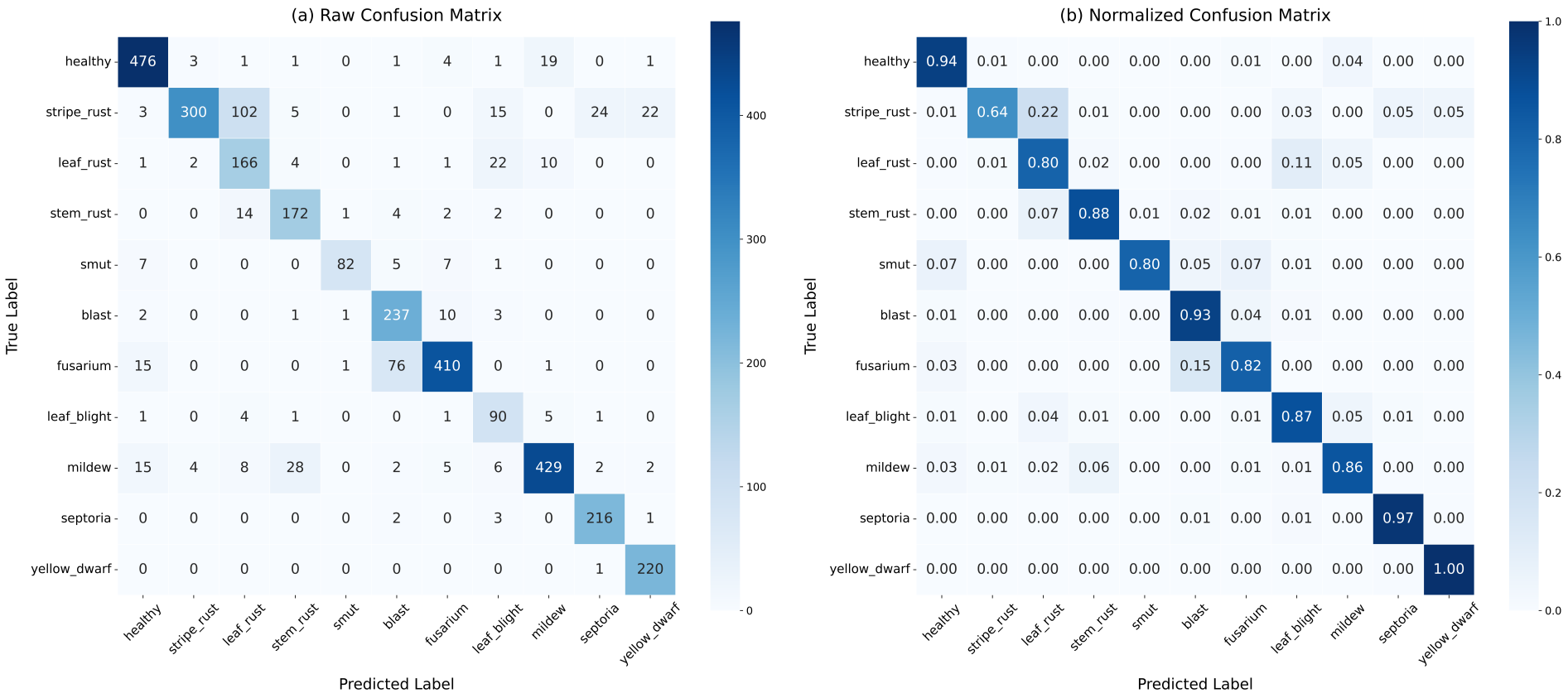}
  \caption{Left: raw confusion matrix. Right: row-normalized confusion matrix.}
  \label{confu}
\end{figure}

Table~\ref{percls} reports the per-class Precision, Recall, and F1-scores averaged over five random seeds, and Figure~\ref{confu} presents the confusion matrix from a representative run. TGDA-CLIP achieves the highest F1-scores on yellow dwarf, septoria, and healthy, whereas leaf rust and leaf blight exhibit relatively lower F1-scores of 65.42\% and 77.93\%, respectively. Leaf rust has relatively low Precision, while stripe rust exhibits comparatively low Recall, reflecting different error patterns. Consistent with these results, the confusion matrix reveals inter-class confusion among leaf rust, leaf blight, and stripe rust, potentially attributable to similarities in symptom appearance. Confusion is also observed between fusarium head blight and blast, both of which affect wheat heads and exhibit overlapping visual characteristics. As shown in Table~\ref{percls}, smut achieves an F1-score of 87.27\% with only 103 training images, while septoria and yellow dwarf attain 93.09\% and 93.88\% with 222 and 220 images, respectively. Spearman rank correlation further shows a weak positive association between the number of training samples and per-class F1-scores with $\rho$ equal to 0.29 and $p$ equal to 0.39, which is not statistically significant. These results reveal no consistent relationship between sample size and classification performance, suggesting that sample size alone does not determine recognition performance for each category.

\begin{table}
\centering
\caption{Analysis of RSA. Comparison of the residual adapter with alternative adaptation strategies.}
\label{SVRA}
\begin{tabular}{c  c}
\toprule
 & Acc \\
\hline
 Original image encoder & $77.99 \pm 0.32$\\
 +LinearProj. & $79.09\pm0.21$\\ 
 +LoRA &$78.21\pm0.31$ \\
 +Linear Adapter & $73.36\pm0.91$\\
 +Residual Adapter & $\mathbf{85.35 \pm 0.83}$\\
\bottomrule 
\end{tabular}

\end{table}

\subsubsection{Analysis of RSA} Without any additional module in the CLIP image encoder of our model, TGDA-CLIP achieves 77.99\% accuracy on WSDD11, indicating that CLIP features remain within the natural domain and are not fully adapted to wheat disease images. A straightforward attempt involves introducing a linear projection layer at the output of the image encoder, which brings an improvement of 1.1\% in the Table~\ref{SVRA}. However, this limited gain indicates that simple linear transformations are insufficient to capture the wheat disease regions from wheat images. Motivated by this observation, we explore inserting adaptation modules directly within the image encoder rather than solely modifying its output. LoRA is a parameter-efficient strategy, reducing adaptation cost via low-rank decomposition, but the result indicates that its constrained updates lack sufficient expressive capacity to model the disease visual patterns. In addition, inserting vanilla linear adapters also degraded performance, suggesting that direct modification harms CLIP’s strong representational structure. In contrast, our residual adapter effectively fine-tunes the encoder, maintaining pretrained knowledge while enhancing its sensitivity to wheat diseases.

\begin{table}
\centering
\caption{Analysis of feature-level distillation in GDD. Comparative Evaluation of Distillation Strategies.}
\label{KL}
\begin{tabular}{c  c}
\toprule
Method & Acc \\
\hline
  KL Divergence & $\mathbf{85.35 \pm 0.83}$ \\
Cosine Feature Alignment & $84.92 \pm 0.65$ \\
L2 Feature Alignment & $84.75 \pm 0.79$ \\
\bottomrule 
\end{tabular}

\end{table}

\begin{figure}[t]          
  \centering
  \includegraphics[width=0.8\linewidth]{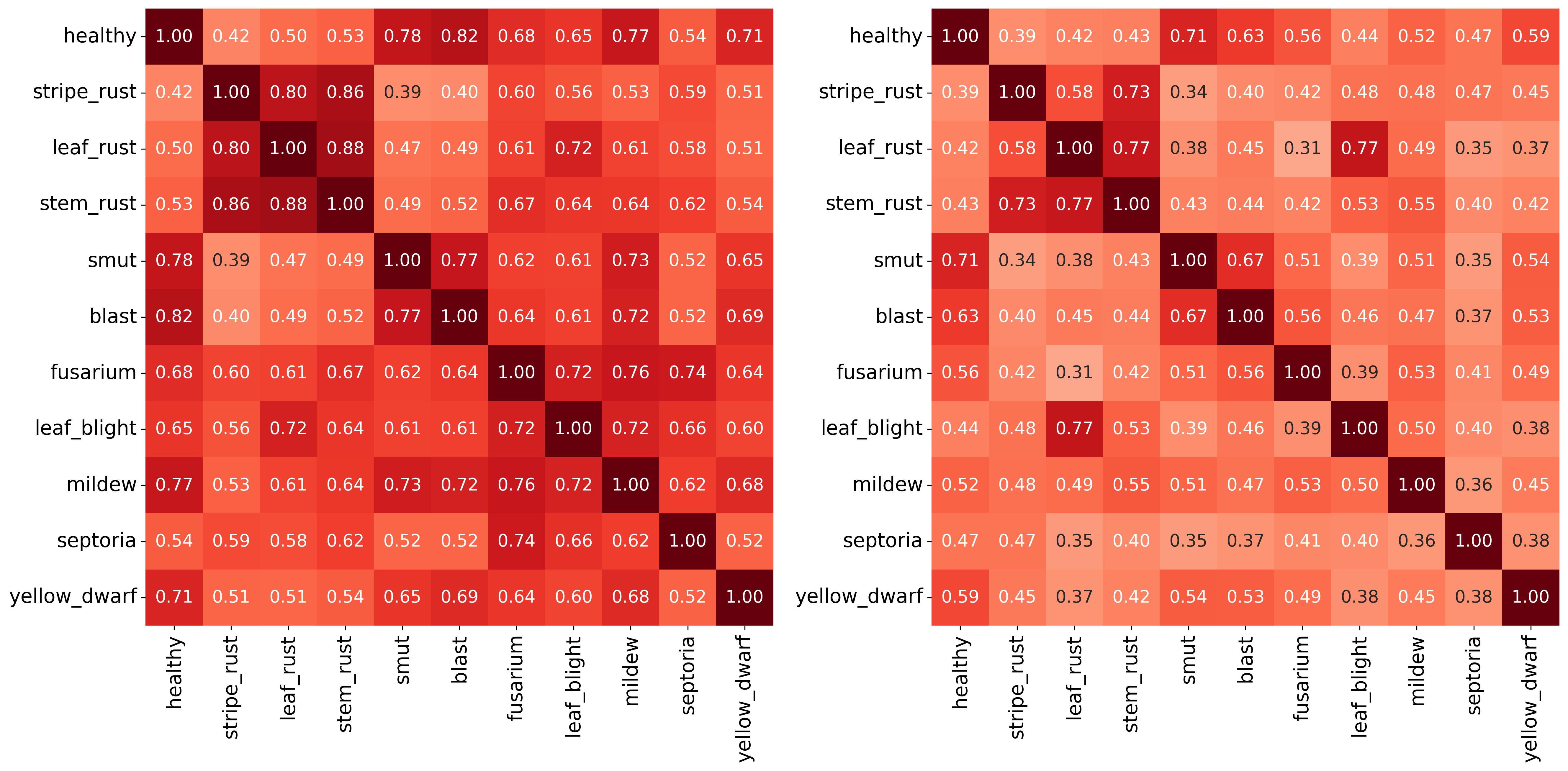}
  \caption{Left: the inter-class similarity of the fixed template (“a photo of a [class]”. Right: the inter-class similarity of the position-aware learnable text prompt.}
  \label{heatmap}
\end{figure}





\subsubsection{Analyses of TGDR} 

\begin{figure}[t]          
  \centering
  \includegraphics[width=0.7\linewidth]{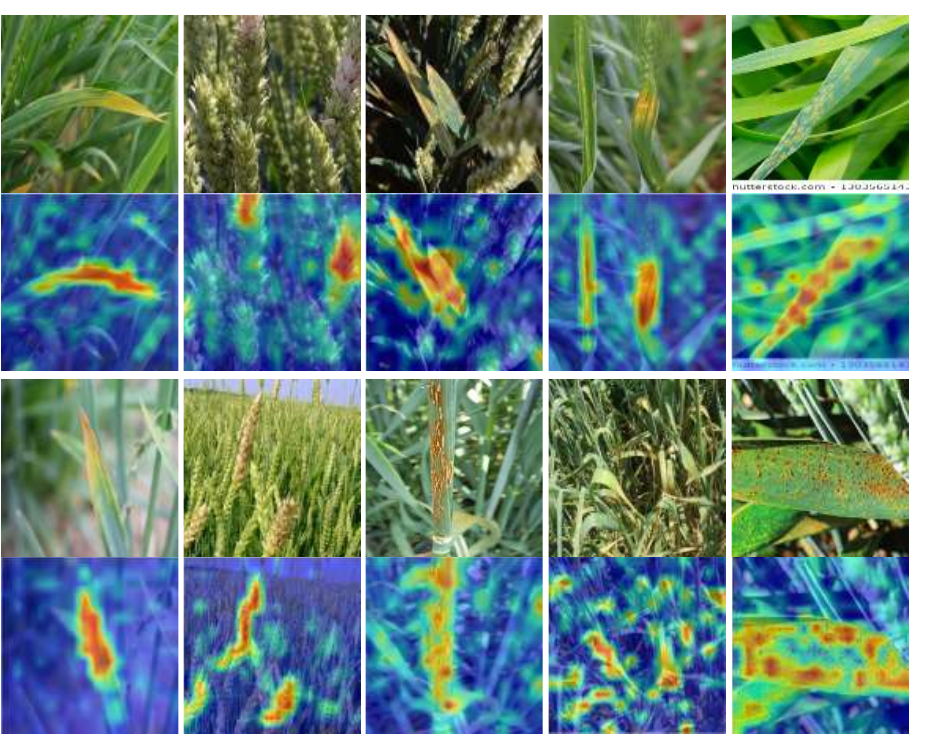}
  \caption{Visualization of attention maps across the cross-modal disease refinement module.}
  \label{att}
\end{figure}

In the Text-Guided Disease Refinement (TGDR), position-aware learnable text prompts are introduced to capture disease-specific semantic representations, which subsequently guide Cross-Modal Refinement (CMR) to emphasize visually salient regions associated with disease characteristics. As shown in Figure~\ref{heatmap}, the learnable text prompts exhibit markedly lower inter-class similarity compared to the fixed template (“a photo of a [class]”), indicating that they capture more discriminative semantic cues for distinct diseases. Moreover, the attention visualizations in Figure~\ref{att} demonstrate that the CMR’s focus aligns closely with disease lesion areas, confirming that the learned prompts effectively steer the visual attention toward semantically relevant regions, thereby yielding more refined and informative visual representations.

\subsubsection{Analysis of Feature-Level Distillation in GDD} To evaluate the effectiveness of different feature-level distillation strategies, we compare three commonly used alignment strategies. As shown in Table~\ref{KL}, KL divergence achieves the highest classification accuracy, outperforming both cosine and L2 feature alignment. This result suggests that KL-based distillation is more effective in transferring disease-specific information from the teacher to the student. By aligning normalized feature-response distributions, KL-based distillation transfers the teacher's relative activation patterns to the student, helping preserve subtle discriminative cues for distinguishing visually similar wheat diseases. In comparison, cosine feature alignment primarily constrains the directional consistency of feature representations, which may weaken its ability to transfer discriminative information. L2 feature alignment directly penalizes element-wise differences between feature embeddings and may impose overly restrictive constraints when the teacher and student exhibit different representational characteristics.

\begin{table}
\centering
\caption{Hyperparameter Analysis of $\tau$, $L$, $\alpha$ and $LR$ on WSDD11 (mean accuracy $\pm$ standard deviation over five random seeds).}
\label{hyper}
\begin{tabular}{>{\centering\arraybackslash}m{0.6cm}|ccccc}
\toprule
\multirow{2}*{$\tau$} & 0.05 & 0.08 & 0.1 & 0.2 & 0.3 \\
\cmidrule(lr){2-6}

& $83.06 \pm 0.81$ & $84.38\pm 0.67$
& $\mathbf{85.35 \pm 0.83}$
& $84.12 \pm 0.96$
& $82.48 \pm 1.18$ \\
\bottomrule
\multirow{2}*{$L$} & 1 & 2 & 4 & 8 & 16 \\
\cmidrule(lr){2-6}

& $84.05 \pm 0.66$
& $84.24 \pm 1.05$
& $\mathbf{85.35 \pm 0.83}$
& $84.03 \pm 0.55$
& $83.85 \pm 1.18$ \\
\bottomrule

\multirow{2}*{$\alpha$} & 0.3 & 0.7 & 0.9 & 1.1 & 1.5 \\
\cmidrule(lr){2-6}

& $83.77 \pm 0.85$
& $84.13 \pm 0.80$
& $\mathbf{85.35 \pm 0.83}$
& $83.91 \pm 0.56$
& $84.26 \pm 0.56$ \\

\bottomrule
\multirow{2}*{$LR$} & 3e-4& 5e-4 & 8e-4 & 1e-3 & 3e-3 \\
\cmidrule(lr){2-6}

& $82.84 \pm 0.31$
& $83.71 \pm 1.05$
& $83.72 \pm 0.85$
& $\mathbf{85.35 \pm 0.83}$
& $83.68 \pm 0.89$ \\

\bottomrule
\end{tabular}
\end{table}

\begin{figure}[t]          
  \centering
  \includegraphics[width=\linewidth]{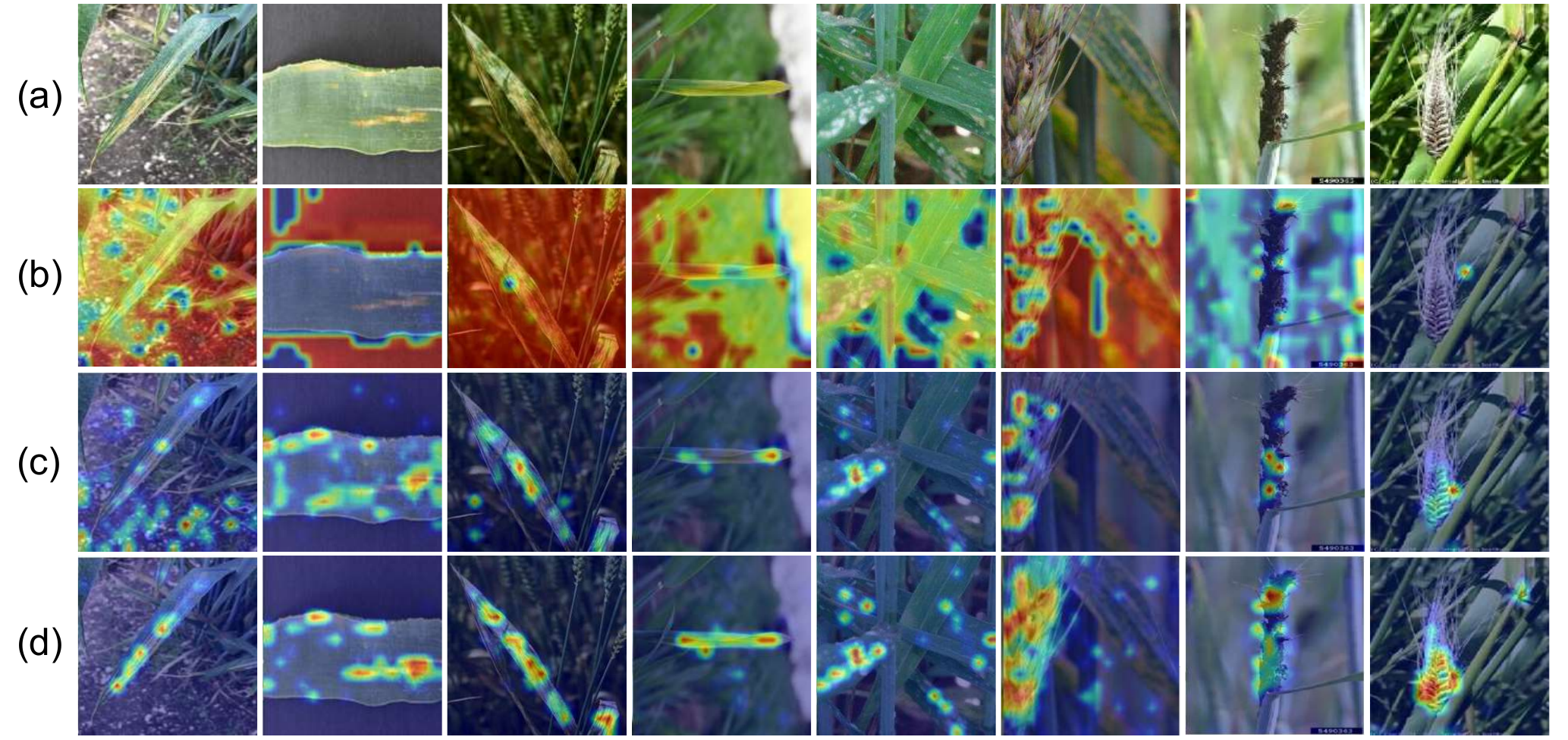}
  \caption{Grad-CAM visualizations of different model configurations on representative wheat disease images. (a) Original images. (b) CLIP. (c) CLIP image encoder with RSA. (d) TGDA-CLIP.}
  \label{CAM}
\end{figure}

\subsubsection{Analysis of Hyper-Parameter} We analyze four key hyper-parameters: the RSA representation balancing coefficient $\tau$, the learnable text prompt length $L$, the dual-path distillation weighting coefficient $\alpha$, and the learning rate $LR$. As WSDD11 has no separate validation set, each hyper-parameter is selected by test accuracy while the others are fixed, which may yield slightly optimistic estimates. Table 13 reports the mean ± std over five random seeds. For $\tau$, accuracy rises from 83.06\% at 0.05 to a peak of 85.35\% at 0.1 and then declines to 82.48\% at 0.3. A small $\tau$ may limit the contribution of disease-specific adaptation, whereas a large $\tau$ may weaken CLIP's pretrained representation. For $L$, the best accuracy is obtained at $L=4$. A shorter prompt may lack the capacity to encode disease semantics, while a longer one may introduce redundancy. For $\alpha$, performance peaks at 0.9, and both smaller and larger values reduce accuracy, indicating that the feature- and classifier-level distillation terms should be balanced. For $LR$, 1e-3 performs best, while lower and higher values reduce accuracy by 1.6\%–2.5\%. Overall, TGDA-CLIP achieves its best performance with $\tau$, $L$, $\alpha$ and $LR$ set to 0.1, 4, 0.9 and 1e-3, respectively. Accuracy varies moderately across all settings (82.48\%–85.35\%) and remains higher than all CLIP-based baselines, indicating that the method is not overly sensitive to these choices.
\subsubsection{Grad-CAM-Based Qualitative Analysis} Figure ~\ref{CAM} compares Grad-CAM maps of CLIP, CLIP with RSA, and TGDA-CLIP. CLIP often shows diffuse activations beyond symptomatic regions. RSA improves focus on disease-related areas but remains incomplete in some cases. TGDA-CLIP produces the most concentrated and complete activations on lesion regions, demonstrating the complementary benefits of TGDR and GDD. The model attends to shared symptom-bearing structures across columns, with leaves in the first five columns and wheat heads in the last three. Disease-specific spatial patterns such as stripe-like versus spot-like activations further show that TGDA-CLIP captures both shared lesion cues and inter-disease distinctions, confirming the effectiveness of the proposed design.

\section{Conclusion \& Limitations}
In this work, we systematically analyze the limitations of existing wheat disease datasets, including insufficient representativeness of disease categories, as well as data redundancy and annotation errors. To overcome these issues, we curate a comprehensive wheat disease dataset named WSDD11, providing diverse and meticulously annotated samples. To the best of our knowledge, WSDD11 is among the few public wheat disease datasets to simultaneously offer relatively broad coverage of key disease categories and highly reliable annotations. Furthermore, we identify and investigate the key challenges inherent in wheat diseases, including substantial variation across temporal stages and apparent sizes within the same disease, as well as high visual similarity among different diseases. To address these challenges, we propose TGDA-CLIP, which leverages textual semantics to guide disease-specific visual representations. Extensive experiments demonstrate that TGDA-CLIP consistently outperforms existing state-of-the-art methods on WSDD11 and three additional plant disease benchmarks, demonstrating its effectiveness and consistent performance across different datasets.

Despite its multi-source composition and visual diversity, WSDD11 has several limitations. First, its representativeness of real-world agricultural environments is constrained by the limited availability of acquisition-related metadata. As shown in Table 2, only a subset of the source datasets, namely Wheat Leaf Dataset\footnotemark[1], Dataset-of-DAE-Mask-main\footnotemark[6], and Yellow Rust Disease in Wheat Database\footnotemark[8], which contribute 22.4\% of the images, provide such metadata. This limits the reliable characterization of the geographical origins and acquisition conditions represented in WSDD11. Second, image-only diagnosis remains challenging when symptoms overlap with those caused by abiotic stresses, natural senescence or mixed infections, particularly in the absence of metadata or complementary diagnostic information. Despite cross-checking by two annotators and subsequent expert review, some residual ambiguity in sample labels cannot be entirely excluded. Third, as WSDD11 has no separate validation split, hyper-parameters were selected on the test set, which may lead to slightly optimistic performance estimates.

\begin{acks}
This work was supported by Natural Science Foundation of Shandong Province under Grant No.ZR2024QF266, Taishan Scholar Program of Shandong Province under Grant No.tstp20221128.
\end{acks}
\bibliographystyle{unsrtnat}
\bibliography{main}

\end{document}